\documentclass[a4paper,10pt,conference]{IEEEtran}
\IEEEoverridecommandlockouts
\usepackage{cite}
\usepackage{amsmath,amssymb,amsfonts}
\usepackage{algorithmic}
\usepackage{graphicx}
\usepackage{textcomp}
\usepackage{xcolor}
\usepackage{booktabs}
\def\BibTeX{{\rm B\kern-.05em{\sc i\kern-.025em b}\kern-.08em
    T\kern-.1667em\lower.7ex\hbox{E}\kern-.125emX}}

\makeatletter
\newcommand{\linebreakand}{%
    \end{@IEEEauthorhalign}
    \hfill\mbox{}\par
    \mbox{}\hfill\begin{@IEEEauthorhalign}
}
\makeatother

\begin{document}

\title{A Temporal Geometric--Information Coordination Framework for Smile Authenticity Recognition: Toward Socially Aware Robotics\\

}

\author{\IEEEauthorblockN{Seyed Ali Eshtehardian}
\IEEEauthorblockA{\textit{Department of Computer Science and Engineering} \\
\textit{Program in Evolution, Ecology, and Behavior} \\
\textit{Michigan State University}\\
East Lansing, MI \\
eshtehar@msu.edu}
\and
\IEEEauthorblockN{Jason H. Moore}
\IEEEauthorblockA{\textit{Department of Computational Biomedicine} \\
\textit{Cedars-Sinai Medical Center}\\
Los Angeles, CA \\
jason.moore@csmc.edu}
\linebreakand
\IEEEauthorblockN{Christoph Adami}
\IEEEauthorblockA{\textit{Department of Microbiology, Genetics, and Immunology} \\
\textit{Department of Physics and Astronomy} \\
\textit{Program in Evolution, Ecology, and Behavior}\\
\textit{Michigan State University}\\
East Lansing, MI \\
adami@msu.edu}
}


\maketitle

\begin{abstract}
Distinguishing genuine from posed smiles is a challenging
aspect of facial behavior recognition in socially aware
robotics. We propose Temporal Geometric Information
Coordination (T-GIC), a compact feature extraction
framework that augments conventional facial geometry
with signed, symmetric short-lag correlations between
eyebrow and cheek trajectories. On PEDFE, T-GIC improves
mean ROC-AUC from 0.7905 to 0.8109 under repeated nested
subject-disjoint cross-validation, adding only 12
coordination features. Lag-specific ablations, adapted
facial-dynamics baselines, temporal surrogate controls,
and subject-level robustness analyses provide evidence
of its complementary discriminative value on PEDFE.
Supplementary feature-level investigations on KDEF-dyn,
DISFA, and DISFA+ characterize cross-region temporal
dependencies across different facial-expression
conditions. These findings highlight the potential
of compact, interpretable temporal representations
for smile authenticity recognition in socially
aware robotic systems.
\end{abstract}


\section{Introduction}

Facial expression recognition (FER) is an important
component of socially aware robotics and human--robot
interaction (HRI), enabling robotic systems to interpret
and respond to human social and affective cues
\cite{rawal2022,mccoll2016}.
A challenging aspect of FER is smile authenticity
recognition (SAR), which distinguishes spontaneous
from deliberately posed smiles. Visually similar
smiles may arise from different affective and
communicative contexts, motivating the investigation
of temporal facial behavior beyond static appearance
\cite{cohn2004timing,ambadar2009smiles}.

Previous psychophysiological and computational studies
have demonstrated the relevance of eyebrow, eye,
cheek, and mouth dynamics to smile recognition
\cite{ekman1990duchenne,schmidt2009comparison,
girard2021duchenne,dibeklioglu2010,
dibeklioglu2012,dibeklioglu2015}.
However, conventional geometric descriptors primarily
characterize individual facial regions, while the
complementary discriminative contribution of short-lag
statistical dependencies between regions remains
comparatively underexplored.

We introduce Temporal Geometric Information Coordination
(T-GIC), a compact and interpretable framework that
augments conventional facial geometry with signed,
symmetric lagged Pearson correlations between
ipsilateral eyebrow and cheek trajectories.
Using MediaPipe facial landmarks
\cite{kartynnik2019facemesh}, T-GIC characterizes
cross-region temporal dependencies at offsets of
80 and 120\,ms without requiring manually annotated
expression phases.

Our primary evaluation on PEDFE \cite{miolla2023pedfe}
demonstrates improved classification performance under
repeated nested subject-disjoint cross-validation.
Supplementary feature-level investigations on KDEF-dyn
\cite{calvo2018kdefdyn} and DISFA+, an extension of
the original DISFA dataset
\cite{mavadati2013disfa,mavadati2012automatic,
mavadati2016disfaplus}, characterize cross-region
temporal dependencies across different facial-expression
conditions, independently of smile authenticity
classification.

The main contributions of this work are:

\begin{enumerate}
    \item A compact facial representation augmenting
    144 geometric features with 12 short-lag
    eyebrow--cheek coordination features.

    \item A systematic evaluation of the discriminative
    contribution of temporal coordination on PEDFE
    through subject-disjoint classification,
    lag-specific ablations, adapted facial-dynamics
    baselines, surrogate controls, and subject-level
    robustness analyses.

    \item Supplementary feature-level investigations
    characterizing cross-region temporal dependencies
    across facial-expression datasets through
    comparisons with temporal surrogate controls.
\end{enumerate}

\section{Related Work}

\paragraph{Facial Behavior in Human--Robot Interaction}

Facial expression recognition provides nonverbal cues
for socially aware robotic systems
\cite{rawal2022,mccoll2016}. However, visually similar
expressions may arise from different affective and
communicative contexts. Smile authenticity recognition
addresses this challenge by investigating differences
between spontaneous and deliberately posed smiles.
Compact and interpretable facial representations
may therefore be useful for context-dependent
social perception in HRI.

\paragraph{Psychophysiology and Smile Recognition}

Psychophysiological studies associate smile behavior
with coordinated movements of the mouth, cheeks,
and eyes \cite{ekman1990duchenne}, while highlighting
the relevance of movement timing, amplitude, velocity,
and eyebrow dynamics
\cite{cohn2004timing,ambadar2009smiles,
schmidt2009comparison}. However, individual facial
actions are not deterministic indicators of emotional
authenticity \cite{girard2021duchenne}.

Computational approaches include dynamic texture
descriptors \cite{zhao2007}, deep-learning
representations \cite{yang2020}, and geometric
descriptions of eyelid, cheek, and lip-corner
dynamics \cite{dibeklioglu2010,dibeklioglu2012,
dibeklioglu2015}. Unlike representations primarily
based on regional motion statistics or feature-level
fusion, T-GIC explicitly characterizes short-lag
statistical dependencies between facial trajectories.
We evaluate its complementary discriminative value
on PEDFE against conventional geometry and adapted
facial-dynamics baselines rather than exact
reproductions of published algorithms.

\paragraph{Temporal Dependence and Evaluation}

Cross-region correlations may arise from shared
expression trends, individual-signal autocorrelation,
or coordinated facial movements. Surrogate-data
methods, particularly iterative amplitude-adjusted
Fourier transform (IAAFT) surrogates
\cite{schreiber1996}, enable investigation of temporal
relationships while preserving selected individual-signal
properties.

Given the heterogeneity of facial-expression datasets
and evaluation protocols \cite{jia2021}, we distinguish
smile authenticity classification on PEDFE
\cite{miolla2023pedfe} from supplementary feature-level
analyses on KDEF-dyn \cite{calvo2018kdefdyn} and
DISFA+, an extension of the original DISFA dataset
\cite{mavadati2013disfa,mavadati2012automatic,
mavadati2016disfaplus}. The supplementary analyses
characterize cross-region temporal dependencies
under different facial-expression conditions without
requiring smile authenticity labels. These investigations
complement the primary classification experiments
without establishing physiological causality or
cross-dataset classification generalizability.

\section{Method}
\label{sec:method}

\subsection{Facial Geometry}

\begin{figure}[t]
    \centering
    \includegraphics[width=\linewidth]
    {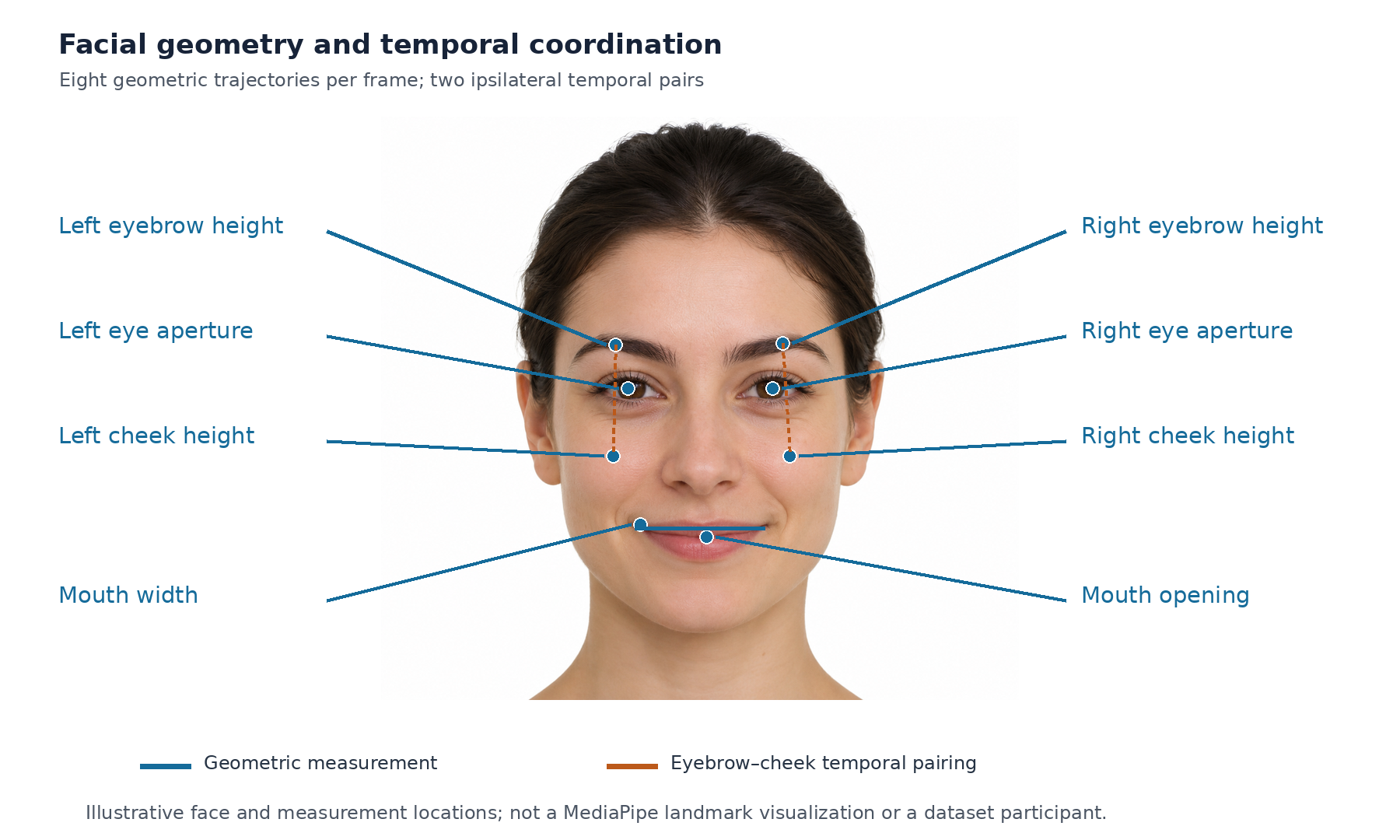}
    \caption{Eight geometric signals (blue) and two
    ipsilateral eyebrow--cheek pairs (dashed orange).
    The facial portrait is AI-generated using OpenAI's
    ChatGPT for illustrative purposes and does not
    represent an experimental participant.}
    \label{fig:facialfeatures}
\end{figure}

Using MediaPipe landmarks \cite{kartynnik2019facemesh},
we extract eight geometric trajectories: left/right
eyebrow height, eye aperture, and cheek height,
together with mouth width and opening. Measurements
are normalized by the interocular distance within
a local coordinate system defined by the eye centers
to reduce sensitivity to facial scale and in-plane
head rotation (Fig.~\ref{fig:facialfeatures}).

Valid observations are ordered by timestamp and
partitioned into three consecutive windows containing
approximately equal numbers of valid frames, without
requiring annotated expression phases. For each signal
within each window, we compute six statistics:
mean, standard deviation, minimum, maximum, range,
and mean absolute velocity:

\begin{equation}
\overline{|v|} =
\frac{1}{n-1}\sum_{i=1}^{n-1}
\left|\frac{s_{i+1}-s_i}{t_{i+1}-t_i}\right|,
\end{equation}

where $s_i$ denotes the signal value at timestamp
$t_i$ and $n$ is the number of valid observations.
The resulting geometry vector
$\mathbf{G}\in\mathbb{R}^{144}$ contains
$3\times8\times6$ features, excluding video metadata
and adaptive phase-boundary indicators.

\subsection{Temporal Geometric Information Coordination}

To capture cross-region temporal dependencies beyond
individual-signal statistics, let $x(t)$ and $y(t)$
denote ipsilateral eyebrow- and cheek-height
trajectories within a window. Their directed lagged
Pearson correlation is

\begin{equation}
r_{x\rightarrow y}(\tau)=
\operatorname{corr}\bigl(x(t),y(t+\tau)\bigr),
\label{eq:directed}
\end{equation}

where $\tau$ denotes the temporal offset.
Observations are aligned through linear interpolation
without extrapolation, using valid pairs within
the same window.

We define symmetric temporal coordination as

\begin{equation}
C_{xy}(\tau)=
\frac{r_{x\rightarrow y}(\tau)+
r_{y\rightarrow x}(\tau)}{2},
\label{eq:symmetric}
\end{equation}

where $C_{xy}(\tau)=C_{yx}(\tau)\in[-1,1]$.
This measure retains signed statistical associations
without implying physiological coupling or causal
directionality.

For two ipsilateral eyebrow--cheek pairs, three
windows, and offsets $\tau\in\{80,120\}$\,ms,
we obtain $2\times3\times2=12$ coordination features.
The proposed T-GIC representation is

\begin{equation}
\mathbf{F}_{\mathrm{T\text{-}GIC}}=
[\mathbf{G}\,\Vert\,\mathbf{C}_{80,120}]
\in\mathbb{R}^{156},
\label{eq:tgic}
\end{equation}

where $\Vert$ denotes concatenation and
$\mathbf{C}_{80,120}\in\mathbb{R}^{12}$ contains
the coordination features. T-GIC increases the
geometric representation dimensionality by 8.3\%.
The selected offsets were identified through
exploratory PEDFE experiments rather than
established physiological delays.

\subsection{Lag-Specific and Temporal Controls}

To distinguish short-lag dependencies from
simultaneous associations, we define

\begin{equation}
C_{xy}(0)=\operatorname{corr}(x(t),y(t)).
\label{eq:zerolag}
\end{equation}

Individual-lag representations are constructed as

\begin{equation}
\mathbf{F}_{\tau}=
[\mathbf{G}\,\Vert\,\mathbf{C}_{\tau}]
\in\mathbb{R}^{150},
\quad \tau\in\{0,80,120\}\,\mathrm{ms}.
\end{equation}

Each contains six coordination features, enabling
equal-dimensionality comparisons between zero-lag
and nonzero-lag dependencies.

We additionally investigate four temporal controls:
circular shifting, which modifies relative alignment
while preserving observed values and circular
autocorrelation; phase randomization, which preserves
spectral amplitudes; iterative amplitude-adjusted
Fourier transform (IAAFT) surrogates
\cite{schreiber1996}, which preserve empirical
amplitude distributions and approximately preserve
power spectra; and self-lag correlations, which
characterize within-signal temporal dependence.

On PEDFE, these controls investigate whether the
discriminative contribution of T-GIC extends beyond
simultaneous associations and individual-signal
properties. In supplementary feature-level analyses,
surrogate comparisons characterize cross-region
temporal dependencies without evaluating
classification performance.

\subsection{Learning and Evaluation}

\paragraph{Smile Authenticity Classification on PEDFE}

Classification uses ten repetitions of nested
subject-disjoint cross-validation with five outer
and three inner folds. Matched representations use
identical subject-level splits. Training-fold
preprocessing includes median imputation,
standardization, and ANOVA $k$-best feature selection.

We employ an RBF support vector machine (SVM)
with balanced class weights and the following
hyperparameter search space:

\begin{equation}
\begin{aligned}
k &\in \{10,20,40,\mathrm{all}\},\\
C &\in \{0.1,1,10\},\\
\gamma &\in \{\mathrm{scale},0.01,0.1\}.
\end{aligned}
\end{equation}

Preprocessing and model selection are restricted
to the corresponding training partitions.
ROC-AUC is computed from held-out decision scores
and averaged across outer folds and repetitions.

Subject-clustered bootstrap and subject-deletion
analyses assess robustness using existing held-out
predictions. These estimates are conditional and
do not account for retraining uncertainty.

\paragraph{Supplementary Feature-Level Analyses}

Supplementary investigations on KDEF-dyn and DISFA+
compare the magnitudes of symmetric cross-region
correlations obtained from original facial trajectories
with those obtained from temporal surrogate signals.
These comparisons examine the extent to which observed
eyebrow--cheek dependencies are retained when relative
temporal relationships are disrupted.

Unlike the PEDFE evaluation, these investigations
operate exclusively at the feature level, without
training classifiers or evaluating smile authenticity
recognition performance.

\section{Datasets}
\label{sec:datasets}

\paragraph{PEDFE}
The Padova Emotional Dataset of Facial Expressions
(PEDFE) \cite{miolla2023pedfe} contains 1,458
validated videos from 56 participants, comprising
707 genuine and 751 posed expressions across six
emotions. Our primary smile authenticity classification
uses 340 labeled videos from 55 subjects.
Feature-extraction diagnostics encompass 1,275
processed videos, distinct from the final evaluation
cohort, which is determined by label matching and
feature availability.

\paragraph{KDEF-dyn}
KDEF-dyn \cite{calvo2018kdefdyn} contains 240
computer-generated facial-expression transitions
from 40 individuals across six emotional categories.
Sequences are generated by morphing neutral and
expressive faces, lasting approximately 1.03\,s
at 30\,fps. We investigate cross-region temporal
dependencies rather than authenticity classification,
as the dataset lacks genuine-versus-posed labels
and its temporal dynamics result from computational
interpolation rather than natural facial movements.

\paragraph{DISFA and DISFA+}
DISFA \cite{mavadati2013disfa,mavadati2012automatic}
contains spontaneous facial behavior from 27
participants, recorded at approximately 20\,fps
with $1024\times768$ resolution.
DISFA+ \cite{mavadati2016disfaplus}, an extension
of DISFA, provides 644 posed facial-action and
expression sequences from nine participants,
comprising over 57,000 frames with
$200\times200$ cropped facial images.

Both datasets provide frame-level facial action
unit (AU) intensity annotations ranging from 0 to 5.
These annotations describe facial muscle activation
rather than smile authenticity. We use DISFA+
for supplementary feature-level investigations
of cross-region temporal dependencies through
comparisons between original facial trajectories
and temporal surrogate signals.

\paragraph{Dataset Characteristics}
Differences in expression elicitation, recording
protocols, facial cropping, and temporal characteristics
across datasets should be considered when interpreting
the observed coordination patterns. Supplementary
feature-level analyses characterize statistical
dependencies without evaluating smile authenticity
classification or establishing emotional authenticity.

\section{Results}
\label{sec:results}

\subsection{PEDFE Classification and Temporal Ablations}
\label{sec:lag-specific}

Table~\ref{tab:main} summarizes the PEDFE classification
results, temporal ablations, surrogate controls, and
adapted facial-dynamics comparisons.

Fixed-window geometry outperforms adaptive-window
geometry, while directional and symmetric correlations
provide additional improvements. The full eyebrow--cheek
configuration (40--160\,ms) achieves 0.8115 ROC-AUC,
whereas the compact T-GIC representation (80/120\,ms)
achieves comparable performance (0.8109) with only
12 additional features. Lag selection is exploratory.

\begin{table}[t]
\centering
\small
\caption{PEDFE classification results across ten
nested cross-validation repetitions. SD denotes
repetition-level standard deviation where reported.
G denotes fixed-window geometry. Adapted baseline
comparisons may involve different evaluation cohorts.}
\label{tab:main}
\setlength{\tabcolsep}{4pt}
\begin{tabular}{lcc}
\toprule
Representation & ROC-AUC & SD \\
\midrule
\multicolumn{3}{l}{\textit{Geometry and temporal ablations}} \\
Adaptive-window geometry & 0.7710 & -- \\
G & 0.7905 & 0.0103 \\
G + directional Pearson & 0.7952 & -- \\
G + symmetric Pearson & 0.8051 & -- \\
G + eyebrow--cheek (40--160\,ms) & 0.8115 & -- \\
\midrule
\multicolumn{3}{l}{\textit{Matched lag-specific comparisons}} \\
G + zero lag & 0.7962 & 0.0149 \\
G + 80\,ms & 0.8038 & 0.0160 \\
G + 120\,ms & 0.8009 & 0.0136 \\
T-GIC (80/120\,ms) & \textbf{0.8109} & 0.0185 \\
\midrule
\multicolumn{3}{l}{\textit{Temporal controls}} \\
Circular shift & 0.8040 & -- \\
IAAFT (10 realizations) & 0.7899 & -- \\
Self-lag & 0.7866 & -- \\
Phase randomization & 0.7830 & -- \\
\midrule
\multicolumn{3}{l}{\textit{Adapted facial-dynamics comparisons}} \\
Landmark dynamics & 0.7585 & -- \\
Eyelid dynamics & 0.6322 & 0.0219 \\
G + landmark dynamics & 0.7825 & -- \\
T-GIC + landmark dynamics & \textbf{0.8173} & -- \\
\bottomrule
\end{tabular}
\end{table}

Under identical subject-disjoint splits, T-GIC
outperforms geometry and all individual-lag
representations. Relative to zero-lag coordination,
the 80\,ms, 120\,ms, and combined configurations
yield ROC-AUC improvements of 0.0077, 0.0047,
and 0.0148, with conditional 95\% bootstrap
intervals of $[0.0031,0.0135]$,
$[-0.0010,0.0107]$, and $[0.0046,0.0261]$,
respectively. Zero-lag coordination improves
over geometry by 0.0057
($[-0.0074,0.0189]$).

The equal-dimensionality comparison between
zero-lag and 80\,ms coordination supports the
complementary discriminative value of nonzero
temporal offsets on PEDFE, although the combined
T-GIC representation contains twice as many
coordination features as individual-lag
configurations.

\begin{figure}[t]
\centering
\includegraphics[width=\linewidth]
{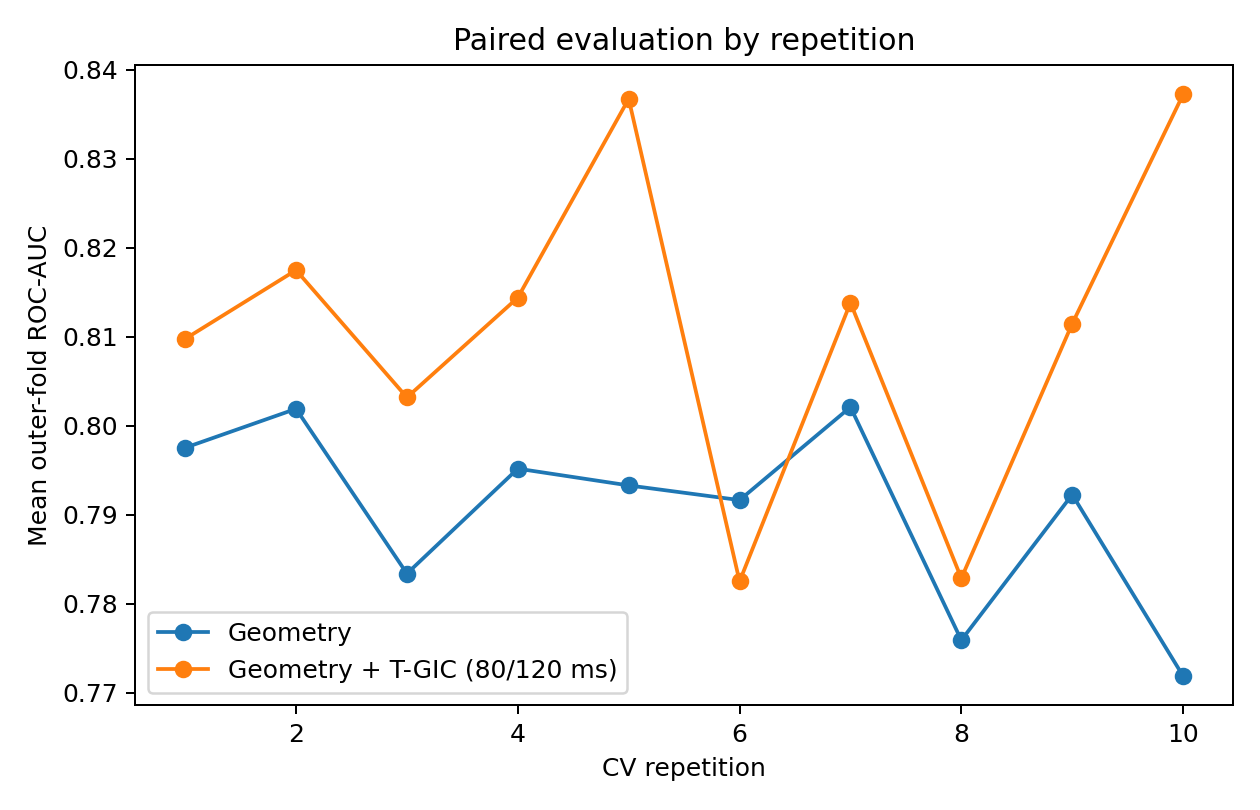}
\caption{Matched ROC-AUC across ten PEDFE
cross-validation repetitions.}
\label{fig:reps}
\end{figure}

\paragraph{Subject-Level Robustness}
Using 2,000 subject-clustered bootstrap resamples
of existing out-of-fold predictions, the estimated
95\% ROC-AUC intervals are $[0.7351,0.8359]$
for geometry and $[0.7587,0.8547]$ for T-GIC.
The paired improvement is 0.0204
($[0.0030,0.0402]$). Subject-deletion analysis
retains positive differences for all 55 exclusions
(range: 0.0165--0.0236).
These intervals are conditional on existing
predictions, exclude retraining and exploratory
representation-selection uncertainty, and are
unadjusted for multiple comparisons.
Fig.~\ref{fig:reps} illustrates the matched
classification performance across repetitions.

\subsection{Temporal Controls and Baseline Comparisons}
\label{sec:external-baselines}

\paragraph{Temporal Surrogate Controls}
Original T-GIC outperforms all temporal controls
(Table~\ref{tab:main}), including all ten IAAFT
realizations. The mean relative spectral error
of 0.00209 indicates close spectral matching.
These findings suggest that preserving individual-signal
amplitude distributions and power spectra alone
is insufficient to reproduce the observed performance
under the evaluated surrogate conditions.
However, circular shifting retains substantial
discriminative utility (0.8040), indicating that
the improvement cannot be attributed exclusively
to precise inter-region temporal alignment.

\paragraph{Facial-Dynamics Baselines}
We compare T-GIC with adapted landmark- and
eyelid-dynamics representations inspired by
previous smile recognition studies
\cite{dibeklioglu2010,dibeklioglu2012,
dibeklioglu2015}. Combining T-GIC with landmark
dynamics yields the highest observed ROC-AUC
(0.8173), suggesting potential complementarity.

In a matched evaluation of 340 videos from
55 subjects, T-GIC ($0.8109\pm0.0185$)
outperforms adapted eyelid dynamics
($0.6322\pm0.0219$) by 0.1787 ROC-AUC,
with positive differences in all ten repetitions.

These baselines are adaptations rather than
exact reproductions of published algorithms.
Comparisons involving different evaluation
cohorts are descriptive.

\subsection{Supplementary Feature-Level Analyses}
\label{sec:external-features}

\begin{figure}[t]
\centering
\includegraphics[width=\linewidth]
{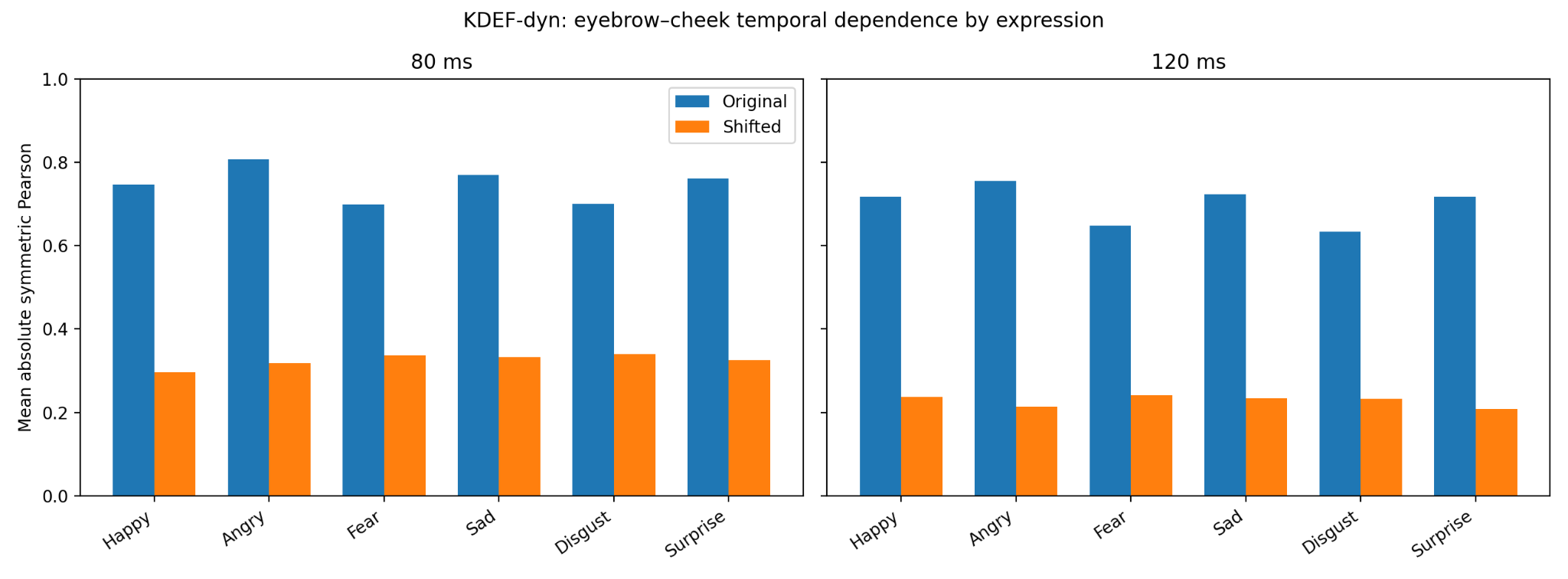}
\caption{Original and shifted eyebrow--cheek
correlation magnitudes across KDEF-dyn expressions.}
\label{fig:kdef}
\end{figure}

\paragraph{KDEF-dyn}
Across 240 clips, original trajectories exhibit
mean absolute correlations of 0.7473 and 0.6988
at 80 and 120\,ms, compared with 0.3247 and
0.2277 for shifted controls. Differences are
positive across all six expression categories
(Fig.~\ref{fig:kdef}), including happiness
(0.4508 and 0.4799, respectively).

\paragraph{DISFA+}
Original trajectories exhibit higher mean absolute
correlations than circular-shift and IAAFT controls
at all evaluated offsets (Table~\ref{tab:disfa-surrogates}).
Comparable patterns occur with native timestamps
and uniform 20\,Hz resampling.

\begin{table}[t]
\centering
\small
\caption{Mean absolute symmetric eyebrow--cheek
correlations on DISFA+ after 20\,Hz resampling.}
\label{tab:disfa-surrogates}
\begin{tabular}{lccc}
\toprule
Condition & 0\,ms & 80\,ms & 120\,ms \\
\midrule
Original & \textbf{0.6023} & \textbf{0.5832}
         & \textbf{0.5493} \\
Circular shift & 0.3292 & 0.3372 & 0.3239 \\
IAAFT & 0.3557 & 0.3632 & 0.3467 \\
\bottomrule
\end{tabular}
\end{table}

Although zero-lag correlations exhibit the highest
mean absolute magnitude, measurable statistical
associations persist at nonzero temporal offsets.
The lower correlation magnitudes observed under
surrogate conditions suggest that relative temporal
relationships contribute to the measured cross-region
dependencies.

Together, the KDEF-dyn and DISFA+ investigations
demonstrate measurable cross-region temporal
dependencies across different facial-expression
conditions. These findings complement the PEDFE
classification experiments by characterizing temporal
coordination at the feature level, without establishing
physiological causality, smile specificity, or
discriminative performance on supplementary datasets.

\section{Discussion}
\label{sec:discussion}

The experimental results highlight the potential of
cross-region temporal coordination to enrich conventional
facial geometry. On PEDFE, T-GIC improves discriminative
performance with only an 8.3\% increase in feature
dimensionality, offering a favorable balance between
representational compactness and classification performance.
The equal-dimensionality comparison between 80\,ms
and zero-lag coordination further supports the value
of incorporating short-lag statistical dependencies
into facial representations. Temporal surrogate
experiments provide additional evidence of the
complementary role of cross-region relationships
beyond individual-signal properties.


The supplementary investigations on KDEF-dyn and
DISFA+ further highlight the relevance of temporal
coordination across diverse facial-expression
conditions. The consistently higher correlation
magnitudes observed in original trajectories
relative to surrogate signals support the utility
of T-GIC for characterizing cross-region temporal
relationships. The presence of these temporal
dependencies, together with the observed
classification improvements on PEDFE, suggests
that cross-region coordination features may
have discriminative potential across additional
facial-expression datasets.

\paragraph{Implications for Socially Aware Robotics}
The compactness and interpretability of T-GIC
make it a promising candidate for perceptual
feature extraction in socially aware robotic
systems. By incorporating cross-region temporal
dependencies alongside conventional geometric
descriptors, T-GIC offers a complementary approach
to representing dynamic social and affective cues.
Its modest feature dimensionality is particularly
attractive for the development of efficient facial
expression recognition pipelines in human--robot
interaction.

\paragraph{Limitations and Future Directions}
The present findings open several directions for
further investigation, including the independent
validation of temporal offsets, the refinement
of coordination-based representations, and the
evaluation of their discriminative utility across
additional datasets. The exploratory offset selection,
conditional bootstrap estimates, and adapted baseline
implementations provide opportunities for further
methodological validation. Future research will
also investigate the integration of T-GIC into
facial expression recognition pipelines deployed
on physical robotic platforms, with particular
emphasis on real-time processing, recognition
robustness, and natural human--robot interaction.

\section{Conclusion}

We introduced Temporal Geometric Information
Coordination (T-GIC), a compact and interpretable
representation combining facial geometry with
short-lag eyebrow--cheek correlations. On PEDFE,
T-GIC improves mean ROC-AUC from 0.7905 to 0.8109
with only 12 additional features. Temporal ablations,
surrogate controls, and subject-level robustness
analyses support its complementary discriminative
value. Supplementary feature-level investigations
on KDEF-dyn and DISFA+ further highlight the presence
of measurable cross-region temporal dependencies
across diverse facial-expression conditions.
Together, these findings establish a promising
foundation for incorporating temporal coordination
into geometric representations of facial behavior
for socially aware robotics.

Future work will investigate independent validation,
cross-dataset classification performance, and the
integration of T-GIC as a feature extraction
component within facial expression recognition
pipelines deployed on physical robotic platforms.
Particular attention will be given to real-time
processing, recognition robustness, and the
practical utility of temporal coordination in
natural human--robot interactions.

\section*{Reproducibility and Ethics}

\paragraph{Reproducibility}
Feature extraction and evaluation protocols are
described in Section~\ref{sec:method}.
For PEDFE classification, preprocessing, feature
selection, and hyperparameter optimization are
restricted to training partitions, with identical
subject-level splits for matched comparisons.
Implementation scripts and experimental configurations
are maintained as part of the research project.

\paragraph{Ethical Considerations}
Although T-GIC uses derived geometric and temporal
features rather than explicit identity descriptors,
facial trajectories may retain sensitive biometric
information. Smile authenticity predictions should
be treated as uncertain, context-dependent perceptual
cues rather than definitive assessments of emotions,
intentions, or honesty. The framework is not intended
for consequential decision-making, deception detection,
or psychological assessment. Future robotic applications
should address informed consent, privacy, demographic
variability, and prediction errors. Dataset use and
redistribution remain subject to applicable permissions
and licensing conditions.

\section*{Acknowledgment}

The authors acknowledge the use of OpenAI's ChatGPT
for assistance with manuscript preparation, language
editing, and experimental code development and debugging.
The illustrative facial portrait in
Fig.~\ref{fig:facialfeatures} was generated using AI
exclusively for methodological visualization and was
not included in the experimental data. The authors
retain full responsibility for the scientific
contributions, experimental results, interpretations,
and integrity of the manuscript.

\bibliographystyle{IEEEtran}
\bibliography{references}

\end{document}